# Partial backpropagation for efficient neural network training and adaptation

**Osmar Pinto Neto**

*Department of Kinesiology, California State University San Marcos, San Marcos, California, USA*

Correspondence: osmar@csusm.edu | ORCID: 0000-0002-3978-8320

## Highlights

- Time savings depend on how networks are trained and adapted.
- Loss-gated updates save 10.24% in convolutional network training.
- Periodic vision transformer adaptation saves ~20% beyond optimized full updates.
- Freezing early layers saves 34.96% on Pet data within a 0.30-point accuracy margin.
- Periodic updates save 25.83% on Pet data but fail the accuracy criterion.

## Abstract

Omitting gradients from early network layers can reduce computation, but the resulting time savings depend on how omitted updates affect learning. We examined how update scheduling, optimizer-state treatment, and execution conditions influenced this tradeoff across convolutional neural network (CNN) and Vision Transformer (ViT) training and adaptation. In a prespecified nine-seed CIFAR-10 ResNet-18 confirmation, loss-gated partial backpropagation with Adam moment continuation (LGPB-MC) reduced training time by 10.24% relative to full Adam, with an accuracy difference of −0.548 percentage point within the 1.0-point noninferiority margin. CNN controls favored continuing prefix motion over freezing by 0.577 point; offline rate-matched schedules remained competitive. In a 300-epoch ViT experiment, loss gating incurred a 14.705-point accuracy deficit, compared with 1.227 points for matched periodic selection at comparable time savings. During five-epoch adaptation of trained ViT checkpoints, periodic updates saved 19.69–20.84% of complete time beyond optimized bfloat16 (BF16) execution, although one of two sources exceeded the 0.30-point accuracy screen. A prespecified Oxford-IIIT Pet evaluation used an ImageNet-pretrained ResNet-18, 24 fresh adaptation seeds, and an untouched official test set. Primary periodic-r4 refreshing saved 25.83% but failed the accuracy criterion (−0.558 point). Secondary prefix freezing saved 34.96%, with an accuracy difference of −0.114 point (95% CI −0.262 to +0.035), meeting the joint quality/time criterion. Partial backpropagation therefore provided useful savings under specific conditions; its practical value depended on the update policy and the training or adaptation setting.

## 1. Introduction

Training a neural network requires both computing its output and determining how its parameters should change. The backward pass computes the gradients used for those changes and accounts for a substantial part of training time. Partial backpropagation omits selected gradient computations while continuing to update other parts of the network. The practical question is whether this reduction in computation saves time without an unacceptable loss of accuracy.

The cost of an individual update does not fully answer this question. A less expensive update may reach a target accuracy sooner, produce a different accuracy within a fixed training budget, or require enough additional training to offset its computational saving. The comparison also depends on how efficiently full backpropagation is implemented. Changes in attention layout, numerical precision, and execution backend can improve the reference method and reduce the apparent advantage of a selective method. Training-efficiency benchmarks therefore emphasize measured time, the definition of the workload, and tuning procedures [1].

A further distinction concerns what happens to a parameter when its current gradient is omitted. In Adam, updates depend on moment estimates accumulated from earlier gradients. Providing an explicit zero gradient allows these estimates and the optimizer's update count to advance; leaving the gradient undefined pauses the parameter and its optimizer state in the implementation tested here. Thus, omitting a gradient does not necessarily mean freezing the corresponding parameter. The schedule of omissions and the treatment of optimizer state must be considered together.

We studied a network divided into an early group of layers, termed the prefix, and the remaining layers, termed the suffix. Loss-gated partial backpropagation with Adam moment continuation (LGPB-MC) uses the loss already computed in the forward pass to decide whether to omit the prefix gradient. The suffix receives its current gradient on every update. During a partial update, explicit zero gradients advance the prefix Adam state, and the next update is full. This rule provides an online selection method without an additional model evaluation. Comparisons with freezing, displacement replay, and schedules that do not use the current loss allow the effects of this complete procedure to be examined.

The value of prefix updating may also differ between training a network from scratch and adapting an existing model. We examined both settings using convolutional neural networks (CNNs) and Vision Transformers (ViTs). The training studies included a prespecified CNN confirmation, optimizer-state and scheduling controls, and a from-scratch ViT extension. In the adaptation studies, we first improved the full-gradient execution baseline and then compared full, frozen-prefix, and periodic-prefix updates. These comparisons tested whether selective updating retained a time advantage after conventional execution improvements.

A subsequent prospective evaluation used Oxford-IIIT Pet and an ImageNet-pretrained ResNet-18 to examine transfer adaptation on a separate dataset. Its official test set remained unopened through development and final training. This evaluation complemented the adaptation of already trained ViT checkpoints on the same domain. Together, the studies provided comparisons across from-scratch CNN and ViT training, same-domain ViT adaptation, and ImageNet-to-Pet transfer. Architecture, initialization, pretraining, dataset, and training budget were not varied independently, so differences among these settings do not identify a single causal factor.

The purpose of this study was to determine under which tested conditions partial backpropagation reduced training or adaptation time while maintaining accuracy within prespecified margins. We compared update schedules and optimizer-state treatments and evaluated selective updates against optimized full backpropagation. The study combines a defined online method, LGPB-MC, with controlled comparisons of alternative procedures and their accuracy/time tradeoffs. Each experiment retains its documented confirmatory or exploratory status.

## 2. Related work

### 2.1. Selective backward computation

Previous approaches have omitted backward computation at different levels. FreezeOut progressively excluded layers from backpropagation [2], Selective-Backprop used forward losses to prioritize examples for backward updates [3], and LayerDropBack introduced stochastic layer omission while preserving the forward network [4]. Layer-cyclic selective backpropagation (LCSB) more recently combined selective layer gradients with AdamW momentum-based updates during on-device large language model fine-tuning [18]. That study used low-rank adaptation (LoRA) and selection across multiple layers. Here, we examined a fixed early prefix, distinguished explicit zero gradients from undefined gradients, and measured paired training or complete adaptation times across CNN, ViT, and Pet workloads. LGPB-MC makes a decision for each mini-batch, always computes current suffix gradients, and allows no consecutive partial steps. Its selection requires no additional model evaluation. Offline rate-matched controls compared loss-informed selection with schedules that received an omission budget but did not use current losses. These controls do not establish calibration-free equivalence on a new workload.

### 2.2. Optimizer state and adaptation

Adam maintains first- and second-moment estimates of gradients and applies a bias correction that depends on the update count [5]. Consequently, an omitted gradient has different effects when represented by zero or left undefined. AdamW adds decoupled weight decay [6], whose application also depends on whether the parameter remains active in the optimizer. We distinguished these state transitions from the decision to compute a gradient. The original study also included Adan as an independently evaluated adaptive-optimizer comparator [7].

For adaptation, the cost of obtaining a source model and the additional cost of updating it are separate quantities. Linear probing followed by full fine-tuning is an established strategy for using a pretrained model [8]. We included a head-then-full control in the pretrained ResNet study and compared full, frozen-prefix, and periodically refreshed training in the later ViT and Oxford-IIIT Pet studies. Each adaptation setting had its own source models, budget, and evaluation rules.

### 2.3. Execution and alternative training strategies

Mixed-precision training can reduce execution cost [9]. The timm ViT implementation separates packed queries, keys, and values (QKV) using unbind and supports scaled dot-product attention (SDPA) [10]. We used these established practices to improve the full-gradient reference before evaluating selective updates. This comparison distinguishes savings from the execution implementation from those obtained by omitting gradients.

Other approaches reduce the work performed by the network or change how it is trained. Token Merging reduces the number of tokens processed by a transformer [11], whereas decoupled greedy learning uses local objectives to relax dependence on a full backward signal [12]. MixUp regularizes training with convex combinations of pairs of examples and their labels [17]. We examined related efficiency ideas in supporting experiments. The local-objective and token-merging variants adapted these ideas to our setting; they did not reproduce the complete published procedures.

# 3. Partial backpropagation and state continuation

## 3.1. Model partition and online selection

Let the trainable parameters be divided into an early prefix P and a remaining suffix S, with mini-batch loss $\ell_t$ at update t. In the CIFAR-adapted ResNet-18 with GroupNorm [13,14], the prefix consists of the stem and first residual stage and contains 1.34% of the parameters. The suffix contains the remaining stages and classifier. Early layers operate on relatively large spatial activations, so the prefix's share of backward computation is substantially larger than its parameter share.

The LGPB-MC controller maintains an exponential moving average of the observed pre-update loss. The first update is full and initializes the reference. Subsequent decisions use the previous reference, before it incorporates the current loss:

$$m_t = \rho \, m_{t-1} + (1 - \rho) \, \ell_t$$

with decay $\rho = 0.95$. If the preceding update was full and the current loss does not exceed the previous reference ($\ell_t \leq m_{t-1}$), the controller selects a partial update. Otherwise, it computes a full gradient. Every partial update is followed by a full update. The reference persists across epoch boundaries. The rule requires neither a probe forward pass nor a backward computation before the decision.

## 3.2. Gradient and optimizer semantics

A full update computes current loss gradients for all trainable parameters. A partial update requests differentiation only with respect to S. The suffix receives the same derivative of the current loss that full differentiation would provide, subject to execution arithmetic. The current prefix loss gradient is omitted. Under moment continuation, Adam instead receives an explicit zero tensor for each prefix parameter.

Writing u and v for Adam's first and second moments, a partial prefix step with an explicit zero gradient applies:

$$u_t^P = \beta_1 u_{t-1}^P \, , \quad v_t^P = \beta_2 v_{t-1}^P$$

$$\theta_t^P = \theta_{t-1}^P - \eta_t \frac{\hat{u}_t^P}{\sqrt{\hat{v}_t^P} + \varepsilon}$$

where $\hat{u}_t^P$ and $\hat{v}_t^P$ denote the bias-corrected moments using the incremented optimizer age. Prefix parameters can still move on a partial step because the decayed first moment retains information from earlier full gradients. For standard hyperparameter values ($\beta_1 = 0.9, \beta_2 = 0.999$), the uncorrected moment ratio $|u_t^P| / \sqrt{v_t^P}$ scales by $\beta_1 / \sqrt{\beta_2} \approx 0.90045$ on a partial step, though step-dependent bias correction, learning-rate schedules, ε, and decoupled weight decay under AdamW also shape the actual parameter displacement. By comparison, a prefix whose gradient is left undefined is inactive in the tested optimizer implementation: its parameters and optimizer age remain unchanged (prefix freezing). Displacement replay is a third operational behavior, repeating a previous parameter displacement without reproducing Adam's internal state transition.

Moment continuation specifies how LGPB-MC handles an omitted prefix gradient. Freezing and displacement replay provide alternative controls. In the later periodic ViT and Pet adaptation studies, inactive prefix gradients were undefined and optimizer state was paused. Those periodic schedules therefore represent a different selective-update procedure from LGPB-MC.

### 3.3. Cost and quality

If a fraction q of updates are partial, a simple per-update accounting approximation is:

$$C_{avg} \approx (1 - q)\, C_F + q\, C_P + H$$

where the full-update ($C_F$) and partial-update ($C_P$) costs include the forward pass and suffix learning, and H represents selection and routing overhead per update. This expression describes per-step execution savings; it does not determine the number of updates needed to achieve a quality target. We therefore report both task accuracy and measured wall time, preserving each study's fixed-budget or time-to-target interpretation.

## 4. Experimental design

### 4.1. Study structure

The study included a prespecified CNN confirmation, follow-up mechanism and sensitivity comparisons, a ViT training extension, adaptation under optimized execution, supporting diagnostic experiments, and a prospective 24-seed Oxford-IIIT Pet evaluation. Table 1 identifies the independent learning units and the operations included in each timing measure. Protocols fixed before evaluation and exploratory analyses retain their original inferential status.

**Table 1.** Experimental design and timing measures. A training seed identifies a learning trajectory; repeating its execution in another hardware session does not provide an independent accuracy observation.

| Study | Learning units and workload | Comparison | Primary time scope |
| --- | --- | --- | --- |
| CNN confirmation | Nine seeds; CIFAR-10 ResNet-18-GN; 30 epochs | LGPB-MC, Adam, Adan | Training wall; warm-up and validation excluded |
| CNN controls and extensions | Six seeds per phase; 96 runs in four phases | Blind schedules, state alternatives, partition, dataset and AdamW | Separately instrumented training wall |
| ViT extension | Six seeds; six-block CIFAR-10 ViT; 300 epochs | Full, gated, periodic and replay | Training wall; fixed final epoch |
| Optimized full adaptation | Two trained ViT sources; six timing sessions; five epochs | FP32/math, BF16/math, BF16/automatic | Complete defined adaptation workflow |
| Selective optimized adaptation | Same two sources; six timing sessions; five epochs | Full, frozen cut3, periodic cut3/r4 | Complete defined adaptation workflow |
| Independent Pet adaptation | 24 fresh seeds; ImageNet ResNet-18; 224px; 15 epochs | Full BF16, frozen prefix, periodic r4 | Complete adaptation; official-test assessment separate |

## 4.2. CNN confirmation and follow-up controls

The CNN experiments used CIFAR-10 and CIFAR-100 [15], each with 50,000 training and 10,000 evaluation examples at $32 \times 32$ resolution. ResNet-18 was adapted to small images using a $3 \times 3$ stride-one stem, no initial max-pool, and GroupNorm. The CIFAR-10 model contained 11,173,962 parameters. Training used a batch size of 256, including the final incomplete batch, random crops after four-pixel padding, and horizontal flips. The learning rate followed per-update cosine decay to 1% of its starting value over 30 epochs (5,880 updates).

Adam and LGPB-MC used an initial learning rate of 0.0003. Adan's official implementation used 0.001, selected in a small development comparison. Weight decay was zero in the original confirmation; the AdamW extension used 0.0005 with the same controller. Within each study and seed, methods started from identical weights and used matched mini-batch and augmentation streams. Each timed run followed 196 excluded warm-up updates and exact restoration of the model and optimizer. Execution order was balanced across paired seeds. The nine confirmatory seeds (41–49) were reserved until the controller, learning rates, timing procedure, and analysis had been fixed (Appendix A.1).

Follow-up experiments comprised 36 mechanism runs, 36 sensitivity runs, 12 CIFAR-100 transfer runs, and 12 AdamW runs. Random and periodic controls used the archived mean partial-update rate for each epoch. Partial steps were nonadjacent, and the first step of each epoch was full. These controls matched the omission budget without accessing current training losses, but they required an offline reference profile; they therefore do not establish that an uncalibrated schedule would reproduce the same epoch-by-epoch allocation. LGPB-MC imposed no additional full-update requirement at epoch boundaries. Freezing and replay used the same loss-gate formula as LGPB-MC but changed the parameter update. Their subsequent losses and selection decisions consequently followed their own trajectories. These comparisons evaluated complete training procedures, rather than state dynamics under a fixed sequence of omission decisions.

## 4.3. ViT transfer and trained-source adaptation

The ViT extension followed the patch-based design [16], with six transformer blocks, hidden dimension 192, three attention heads, MLP dimension 768, $4 \times 4$ patches, and $32 \times 32$ CIFAR-10 inputs. Its 300-epoch AdamW training procedure used weight decay 0.05, label smoothing 0.1, MixUp [17] with $\alpha = 0.2$, and dropout 0.1. The full-training procedure met its development readiness criteria before evaluation on six reserved seeds. Gated and matched-periodic methods omitted gradients from the first two of six transformer blocks, one-third of block depth, at comparable rates. This two-block boundary applied to from-scratch ViT training; the separate trained-ViT adaptation study used three blocks. Architecture, regularization, and training duration changed together relative to the CNN study, so the comparison tested transfer to a different training configuration without isolating architecture alone.

The trained-ViT adaptation study used two saved checkpoints, source1501 and source1502, trained on 45,000 examples with a fixed 5,000-example development-validation split. Adaptation lasted five epochs, comprising 880 updates at batch size 256, with initial learning rate 0.0001, weight decay 0.05, and label smoothing 0.1. Full and selective methods shared source weights, fresh AdamW initialization, data and augmentation streams, MixUp, the global learning-rate schedule, and dropout seeds. Bfloat16 (BF16) execution retained 32-bit floating-point (FP32) master parameters and optimizer moments. Cross-entropy loss was computed explicitly in FP32 outside automatic mixed-precision casting (autocast).

All methods in the main adaptation comparisons used the established timm unpacked-QKV attention implementation (Appendix A.4). We first compared full-gradient execution using FP32 with math attention, BF16 with math attention, and BF16 with automatic SDPA, without compilation. We then fixed BF16/automatic SDPA and compared full training with a permanently frozen three-block prefix and a prefix refreshed every fourth update. This prefix comprised three of six transformer blocks, or one-half of block depth. Periodic refreshing produced 220 active prefix updates, compared with 880 for full training. Each experiment repeated the two source-specific learning trajectories across six counterbalanced timing sessions. Final checkpoints were evaluated both with a common FP32 scoring procedure and with each method's own execution precision.

## 4.4. Prospective Oxford-IIIT Pet adaptation

The independent transfer experiment used Oxford-IIIT Pet [19], a 37-class dataset, and a public ImageNet-1K-pretrained ResNet-18 [13] with torchvision IMAGENET1K_V1 weights. A deterministic class-stratified split of the 3,680 official trainval examples produced 2,944 training and 736 development-validation images. The 3,669 official test images were not opened for annotation inspection, preprocessing, or scoring until the evaluation protocol had been fixed and all final training trajectories had finished. The official archives had been downloaded earlier, but their contents had not been used for test evaluation. This study changed the dataset, resolution, and pretrained source relative to the earlier experiments; it did not include independent repetitions of pretraining.

A cache prepared once resized each RGB image to a shorter side of 256 pixels and center-cropped it to $256 \times 256$. Training used seeded random $224 \times 224$ crops and horizontal flips; validation and final test scoring used center crops with ImageNet normalization. All methods used BF16 autocast, FP32 parameters and optimizer moments, explicit FP32 cross-entropy, channels-last layout, fused AdamW, deterministic algorithms, and no compilation. BatchNorm running statistics remained fixed while its affine parameters were trained. The 15-epoch budget comprised 690 updates at batch size 64. Backbone and classifier learning rates were $10^{-4}$ and $10^{-3}$, respectively, with one-epoch warm-up, cosine decay to a 0.1 multiplier, and weight decay 0.01. Neither MixUp nor label smoothing was used.

We compared FP32/TF32 and BF16 full adaptation using three development seeds to establish baseline readiness. A separate six-seed comparison estimated paired accuracy variability and timing feasibility for full, frozen-prefix, and periodic-r4 adaptation. The fixed prefix comprised the stem, layer1, and layer2 (683,072 of 11,195,493 trainable parameters; 6.10%); the suffix comprised layer3, layer4, pooling, and the 37-class classifier. The prefix processes early feature maps of approximately $112 \times 112$, $56 \times 56$, and $28 \times 28$ locations, so parameter share does not represent backward cost. Periodic-r4 refreshed the prefix at zero-based global updates 0, 4, 8, …, producing 173 active prefix updates out of 690. On inactive steps, prefix gradients were undefined, pausing AdamW moments, optimizer age, and weight decay. This fixed schedule required neither an archived omission profile nor loss-gate calibration.

After development review, 24 disjoint evaluation seeds (2801–2824) were fixed for all three methods. Within each seed, methods shared initial backbone and classifier weights, sample order, crop and flip streams, and the global learning-rate schedule. Each of the six possible execution orders occurred four times. Three discarded warm-up updates followed the method's schedule, after which model weights were restored exactly and a fresh optimizer was created. All 72 final trajectories and their training checks were completed before official-test access. Only final-epoch checkpoints were scored, first in common FP32 with TF32 disabled and then in BF16 as a robustness check. Development and evaluation results were not pooled. No schedule changes, checkpoint selection, or accuracy-based stopping occurred after test access.

Complete Pet adaptation time was measured from before cache and model loading. It included setup, warm-up and restoration, training, internal epoch and final validation, and checkpoint, logit, and log writing. Imports, preliminary checks, one-time cache preparation, source pretraining, and independent audits were excluded. Official-test assessment occurred afterward and was timed separately from the adaptation-speed endpoint. The training split, budget, and timing definition were retained from development; no final retraining on all trainval images was performed. Appendix A.5 describes baseline qualification, precision planning, and assessment costs.

## 4.5. Measurement and statistical analysis

All timing measurements were obtained on an NVIDIA GeForce RTX 5080; the adaptation and execution experiments used PyTorch 2.11.0 and CUDA 12.8. TensorFloat-32 (TF32) settings were specified separately from FP32 and BF16 scoring. CNN training time included data augmentation, forward and backward passes, and optimizer updates, but excluded validation and warm-up. Time to target was the cumulative training time through the first end-of-epoch target crossing, without within-epoch interpolation. Complete trained-ViT adaptation time included data and model setup, initial validation, warm-up and restoration, training and augmentation, routing, epoch and final validation, and final checkpoint, logit, and trace writing. Python imports and pre- and post-run audits were excluded. Pet timing is defined separately in Section 4.4. Supporting pretrained-ResNet adaptation and alternative-method experiments used their own timing definitions and input resolutions, including resized $96 \times 96$ inputs where specified in Appendix A.3.

For the nine-seed CNN confirmation, we analyzed paired accuracy differences and log-transformed training-time ratios. The accuracy criterion required the lower bound of the two-sided 95% paired t interval to exceed −1.0 percentage point. The timing criterion required the upper confidence bound on the geometric time ratio to be below 1.0. Six-seed follow-up intervals were exploratory, with five degrees of freedom and no multiplicity adjustment.

For the two-source adaptation studies, the practical accuracy screen required a final deficit no larger than 0.30 percentage point in both scoring modes at each source and session. We reported median complete-time saving percentages and conditional sign tests across the six counterbalanced sessions per source. Six positive time differences out of six give a one-sided sign-test value of $1/64 = 0.015625$ for each source. The prespecified test required both sources to support the timing result: it took the maximum source-specific value and applied a Bonferroni factor of two for the two candidate policies, giving an adjusted value of 0.03125. This conditional inference assumes independent session effects, which shared-machine drift may violate. Repeated sessions do not add independent accuracy observations.

In the Pet evaluation, periodic-minus-full was the primary comparison and frozen-minus-full was the prespecified secondary comparison. Each method's joint efficiency claim required both a one-sided 97.5% lower paired-t bound on common-FP32 test accuracy difference strictly above −0.30 percentage point and a one-sided 97.5% upper paired-t bound on the log complete-time ratio strictly below zero. This intersection–union test used $\alpha = 0.025$ within each method claim. Bonferroni control across the two claims bounded family-wise error at 0.05 under the model assumptions. The secondary claim did not depend on success of the primary comparison, and no confirmatory accuracy-superiority claim was specified. The −0.30-point margin was fixed before the final test set was opened as a strict operational tolerance for this task. On 3,669 held-out examples, 0.30 percentage point corresponds to about 11 net correct classifications. This translation describes the tolerance on the fixed evaluation set; it does not establish an application-wide threshold.

We report Pet paired two-sided 95% t intervals across 24 seeds, geometric mean time ratios transformed to percentage savings, and individual outcomes in the accompanying evidence. Scoring in each method's own BF16 precision and direct frozen-versus-periodic comparisons were descriptive. Accuracy intervals quantify variability across adaptation seeds conditional on one test sample and one public backbone. Timing intervals describe one balanced, interleaved session on the tested GPU; the seeds are not independent timing-session or hardware replications. The analysis assumes paired differences and log ratios are sufficiently regular for t-based inference. The target accuracy half-width was 0.20 point, with a practical cap of 24 seeds and explicit uncertainty in development-based variance estimates (Appendix A.5).

# 5. Results

## 5.1. Training-time savings in the CNN confirmation

LGPB-MC reduced training time by 10.24% relative to full Adam in the prespecified nine-seed CIFAR-10 ResNet-18 confirmation. The geometric paired time ratio was 0.8976 (95% CI 0.8743–0.9215), and every seed ran faster. Mean accuracy differed by −0.548 percentage point (95% CI −0.759 to −0.337), meeting the prespecified one-point noninferiority margin. Each of the nine seeds also remained within one point of its paired Adam baseline. Partial updates accounted for 35.99% of steps.

For the secondary time-to-80% accuracy outcome, the geometric time ratio was 0.9208 (95% CI 0.8714–0.9730), corresponding to a 7.92% reduction in training time to target. Compared with separately tuned Adan, LGPB-MC achieved +2.424 percentage points higher accuracy (95% CI +1.641 to +3.207) and a time ratio of 0.8791 (95% CI 0.8613–0.8972). The Adan comparison is conditional on the initial development search used to select its learning rate (Appendix A.1).

Time savings were also observed in the six-seed follow-up studies (Figure 1). On CIFAR-100, LGPB-MC reduced training time by 9.98%, with a mean accuracy difference of −0.695 percentage point. With AdamW on CIFAR-10, the reduction was 9.66%, with an accuracy difference of +0.028 point and an exploratory 95% CI spanning zero. Across these CNN settings, reductions were approximately 8.5–10.2%, with the corresponding accuracy differences reported separately for each study.

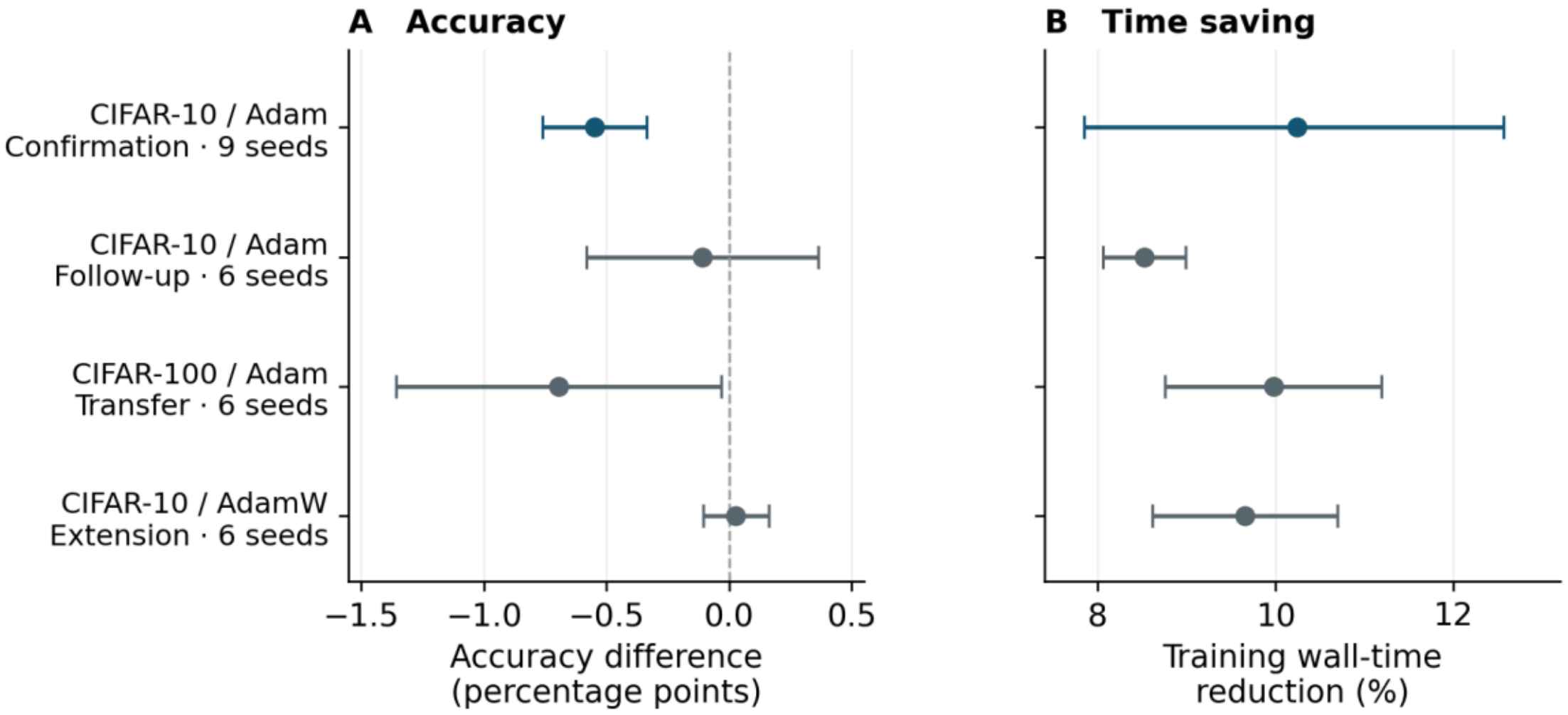

**Figure 1.** CNN accuracy differences and training-time savings in separate paired studies. Left (A): accuracy difference, partial minus full. Right (B): reduction in training wall time from geometric paired ratios. Bars show 95% intervals; only the original nine-seed Adam comparison has prespecified confirmatory inference. Follow-up intervals use six seeds and are exploratory. The studies retain separate timing protocols and are not pooled.

## 5.2. Contributions of scheduling and optimizer-state controls

Schedules that did not use the current loss achieved similar observed CNN accuracy and time savings to LGPB-MC when given the archived epoch-level omission profile. In the six-seed mechanism study,

LGPB-MC averaged 84.793% accuracy, compared with 84.902% for full Adam, and reduced training time by 8.52%. Rate-matched random and periodic schedules achieved 84.798% and 84.833% accuracy, with savings of 8.31% and 8.04%, respectively. Table 2 reports the paired contrasts against LGPB-MC.

**Table 2.** Scheduling and optimizer-state comparisons on CIFAR-10 ResNet-18. Accuracy is LGPB-MC minus comparator; time is the LGPB-MC/comparator geometric wall ratio. All intervals are exploratory paired 95% intervals across six seeds.

| Comparator | Accuracy difference in points [95% CI] | Wall ratio [95% CI] |
| --- | --- | --- |
| Full Adam | −0.108 [−0.580, +0.363] | 0.9148 [0.9101, 0.9194] |
| Random matched | −0.005 [−0.319, +0.309] | 0.9977 [0.9925, 1.0029] |
| Periodic matched | −0.040 [−0.322, +0.242] | 0.9947 [0.9869, 1.0026] |
| Prefix frozen | +0.577 [+0.219, +0.935] | 1.0080 [0.9980, 1.0181] |
| Displacement replay | −0.178 [−0.449, +0.092] | 0.9942 [0.9854, 1.0031] |

Moment continuation was more accurate than prefix freezing in every seed, with a mean advantage of +0.577 percentage point. Displacement replay had numerically higher mean accuracy than moment continuation; the LGPB-MC-minus-replay difference was −0.178 point. Within these complete training procedures, both continuation and replay supported continued prefix movement during omitted-gradient steps.

Changing the prefix boundary and the forced-full update rule altered the time–accuracy tradeoff relative to the fixed LGPB-MC reference. Removing the rule increased partial-step frequency from 35.93% to 55.71%, saved an additional 5.62% of training time, and reduced accuracy by 0.517 point. Enlarging the prefix reduced time by 4.98% and accuracy by 0.823 point. Restricting the prefix to the stem ran 9.62% slower, with an accuracy difference of +0.105 point. Appendix A.2 reports the full intervals.

### 5.3. Sensitivity to update selection in from-scratch ViT training

Loss-gated and periodic selection produced substantially different accuracies in the 300-epoch ViT study despite nearly identical omission rates and training times. Mean final accuracy was 86.402% for full AdamW, 85.175% for matched periodic selection, 71.697% for LGPB-MC, and 72.058% for displacement replay under the loss gate. Partial-update rates were 39.753%, 39.784%, and 39.735% for LGPB-MC, periodic selection, and replay, respectively. LGPB-MC reduced training time by approximately 8.67% and periodic selection by 8.66%, with geometric ratios relative to full training of 0.9133 and 0.9134.

The mean LGPB-MC accuracy deficit was 14.705 percentage points (95% CI 13.545–15.865 points in deficit magnitude). It reached neither the 80% nor the 85% intermediate target in any evaluation seed. Matched periodic selection limited the deficit to 1.227 points at a comparable time saving. In this training configuration, the difference in accuracy was associated with how omissions were scheduled, despite comparable aggregate omission rates.

## 5.4. Full-gradient adaptation under optimized execution

Changing full-gradient execution from FP32/math attention to BF16/automatic SDPA reduced complete five-epoch ViT adaptation time by 43.25% on source1501 and 42.78% on source1502. BF16/math attention saved 18.26% and 18.31%, respectively (Table 3). Every paired BF16 session was faster, and both BF16 procedures remained within the prespecified 0.30-point accuracy margin under common FP32 and own-precision scoring. All methods used the timm unpacked-QKV implementation, which had reduced time by 6.07–9.68% relative to our initial native packed-QKV layout in the operation benchmarks (Appendix A.4). Warm-up checks confirmed that automatic SDPA used the efficient attention kernel in this environment.

**Table 3.** Full-gradient ViT adaptation under different execution conditions. Savings are medians of six paired complete-time percentages against FP32/math within each source. Accuracy is exact across repeated timing sessions. Common scoring uses FP32; own scoring uses each method's training precision.

| Policy | Source | Complete-time saving | Common accuracy | Own accuracy |
| --- | --- | --- | --- | --- |
| FP32 math | 1501 | Reference | 84.70% | 84.70% |
| BF16 math | 1501 | 18.26% | 84.60% | 84.62% |
| BF16 automatic | 1501 | 43.25% | 84.58% | 84.68% |
| FP32 math | 1502 | Reference | 83.88% | 83.88% |
| BF16 math | 1502 | 18.31% | 83.92% | 83.92% |
| BF16 automatic | 1502 | 42.78% | 83.94% | 83.88% |

## 5.5. Additional savings from selective ViT adaptation

Selective updates retained a time advantage over full adaptation with BF16/automatic SDPA. Permanently freezing the three-block prefix saved 26.27% and 26.95% of complete adaptation time on source1501 and source1502, respectively. Refreshing the prefix every fourth update saved 20.84% and 19.69%. Both methods were faster in every paired timing session (conditional adjusted direction-test $p = 0.03125$). Figure 2 and Table 4 show the measured accuracy/time combinations.

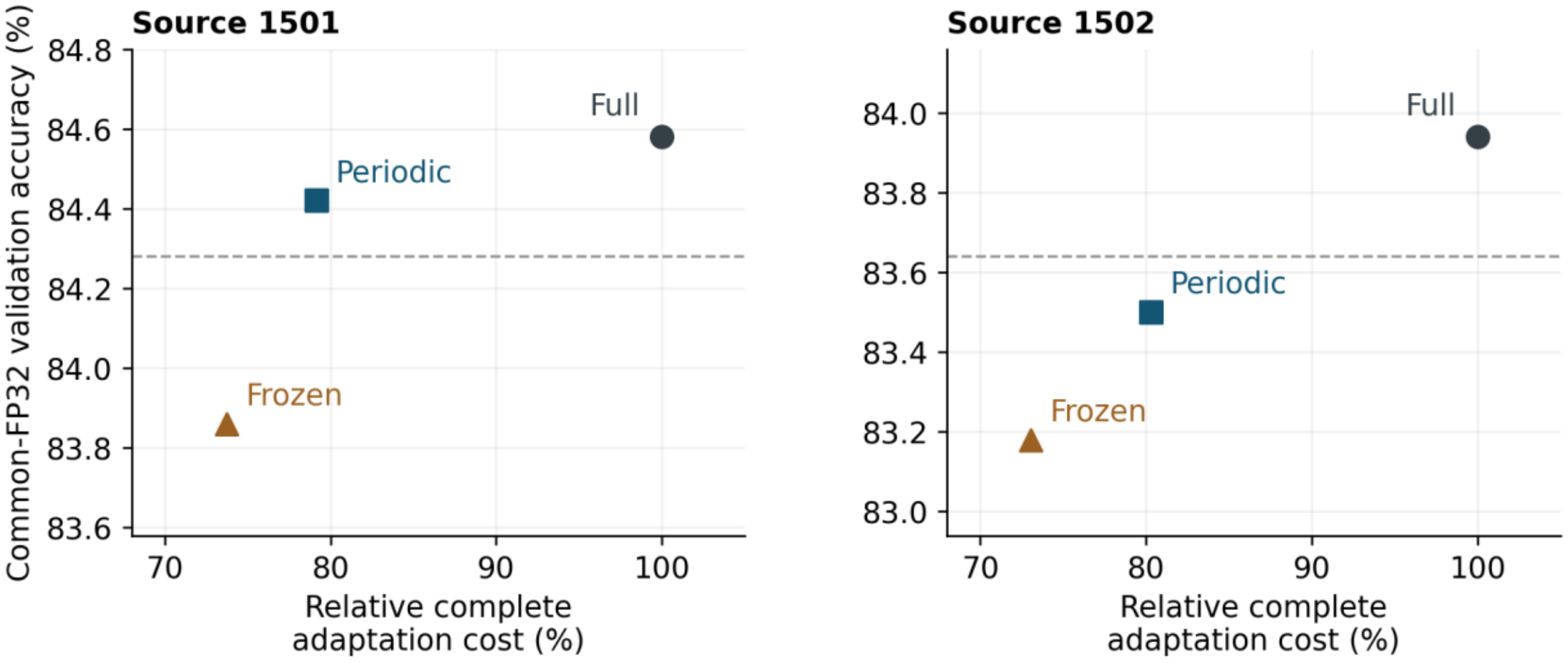

**Figure 2.** Accuracy and relative complete adaptation time for selective ViT updates under optimized BF16/automatic execution. Each panel shows one trained source checkpoint. The horizontal coordinate is 100 minus the median paired complete-time saving versus full training. Vertical coordinates show final common-FP32 validation accuracies. The dashed line marks the prespecified 0.30-point deficit boundary. The three measured configurations represent discrete operating points rather than a continuous frontier.

**Table 4.** Selective ViT adaptation against optimized full training (BF16/automatic). Deficit columns compare candidate with full training under the same scoring policy; positive deficits indicate lower accuracy. Six timing sessions repeat each of two source-specific learning trajectories.

| Policy | Source | Time saving | Common accuracy | Deficit common / own |
| --- | --- | --- | --- | --- |
| Full | 1501 | Reference | 84.58% | 0 / 0 points |
| Frozen prefix | 1501 | 26.27% | 83.86% | 0.72 / 0.90 points |
| Periodic prefix | 1501 | 20.84% | 84.42% | 0.16 / 0.22 points |
| Full | 1502 | Reference | 83.94% | 0 / 0 points |
| Frozen prefix | 1502 | 26.95% | 83.18% | 0.76 / 0.70 points |
| Periodic prefix | 1502 | 19.69% | 83.50% | 0.44 / 0.36 points |

Periodic refreshing improved common-FP32 accuracy relative to freezing by 0.56 and 0.32 percentage points, while increasing median complete time by 8.83% and 8.96% relative to freezing. It retained approximately 20% savings relative to optimized full adaptation. Periodic refreshing met the prespecified 0.30-point accuracy screen for source1501, with deficits of 0.16 / 0.22 points under common FP32 / own-precision scoring, but exceeded it for source1502, with deficits of 0.44 / 0.36 points. Freezing exceeded the screen for both sources. Full training reproduced the qualified BF16 baseline's final weights and optimizer state exactly across all 12 source/session runs.

## 5.6. Frozen and periodic prefixes in independent Pet adaptation

Both selective methods reduced complete Pet adaptation time in every seed. Mean times were 20.872 s for full BF16 adaptation, 15.481 s for periodic-r4, and 13.575 s for freezing. Their mean final common-FP32 official-test accuracies were 90.1358%, 89.5782%, and 90.0223%, respectively. All 72 evaluation trajectories completed without interruption. Table 5 and Figure 3 report the paired estimates and prespecified decisions.

**Table 5. Independent Oxford-IIIT Pet evaluation with 24 fresh adaptation seeds and 3,669 official test examples. All training uses BF16; accuracy is scored in common FP32. Differences are candidate minus full, in percentage points. Time savings use geometric paired complete-time ratios. Brackets show paired 95% intervals. The joint criterion combines the 0.30-point accuracy margin and positive time saving under the two-comparison procedure in Section 4.5. Official-test assessment is excluded from the adaptation clock.**

| Method | Test accuracy | Difference (pp) [95% CI] | Time saving [95% CI] | Joint criterion |
| --- | --- | --- | --- | --- |
| Full BF16 | 90.1358% | Reference | Reference | Reference |
| Periodic r4 (primary) | 89.5782% | −0.558 [−0.721, −0.394] | 25.83% [25.44, 26.21] | Not met |
| Frozen prefix (secondary) | 90.0223% | −0.114 [−0.262, +0.035] | 34.96% [34.66, 35.25] | Met |

The primary periodic-r4 comparison saved 25.83% of complete time (95% interval, 25.44–26.21%) but reduced accuracy by 0.558 points (−0.721 to −0.394 for candidate minus full). Its entire accuracy interval lay below −0.30, so it did not meet the joint quality/time criterion. The prespecified secondary frozen-prefix comparison saved 34.96% (34.66–35.25%), with an accuracy difference of −0.114 points (−0.262 to +0.035). It met both criteria: the lower accuracy bound exceeded −0.30, and the upper log-time-ratio bound was below zero. The common-FP32 lower accuracy bound was 0.038 point above the margin. This result supports noninferiority within the declared tolerance, conditional on the fixed test set and source checkpoint; it does not establish equal or improved accuracy.

Own-BF16 scoring gave accuracy differences of −0.575 points (−0.738 to −0.412) for periodic updating and −0.143 points (−0.292 to +0.006) for freezing. These descriptive results followed the same pattern as common-FP32 scoring. The frozen-prefix own-BF16 lower bound, −0.292 point, was 0.008 point above the −0.30-point benchmark and was not part of the confirmatory joint decision. Complete-time savings ranged from 24.59% to 29.13% for periodic updating and from 34.04% to 37.09% for freezing. The primary accuracy interval had a half-width of 0.164 point, meeting the 0.20-point precision target despite the conservative development projections. The primary comparison remained unsuccessful and the secondary comparison successful under their original prespecified roles.

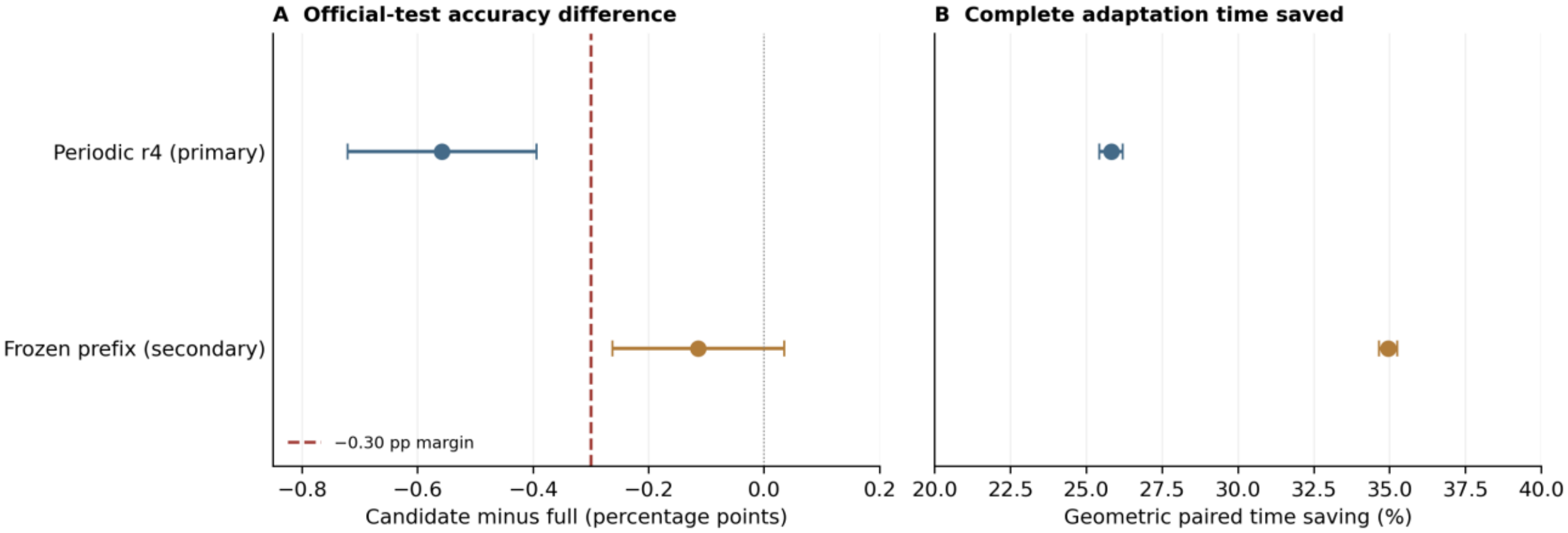

Figure 3. Accuracy differences and complete adaptation time saved on Oxford-IIIT Pet. (A) Official-test accuracy differences from optimized full BF16 adaptation, scored in common FP32, with paired 95% confidence intervals. The dashed line marks the −0.30-percentage-point noninferiority margin; differences are candidate minus full. (B) Geometric paired complete-time savings with 95% confidence intervals. Each comparison uses 24 paired adaptation seeds and the same official test set. Only the prespecified secondary frozen-prefix comparison meets the joint quality/time criterion.

# 6. Discussion

The purpose of this study was to determine when omitting early-layer gradients could reduce training or adaptation time while retaining acceptable accuracy. We addressed this question through comparisons of loss-gated, periodic, and frozen-prefix procedures, optimizer-state controls, and optimized full-gradient references. The main findings were as follows: (1) LGPB-MC met the prespecified accuracy and timing criteria in CNN training, but the value of loss-based selection and continued prefix motion differed across training procedures; (2) selective updates retained savings under optimized adaptation, with periodic refreshing recovering accuracy relative to freezing in trained ViTs and freezing meeting the joint criterion in Pet transfer; and (3) measured efficiency depended on implementation overhead and which operations were included in the timing measure. These findings identify useful accuracy/time tradeoffs under the tested conditions.

## 6.1. Update scheduling and optimizer-state continuation

LGPB-MC reduced CNN training time by 8.52–10.24% across the confirmation and extensions. The original confirmation met its prespecified accuracy margin; the follow-up studies provided exploratory estimates. This result establishes a useful setting for online prefix-gradient omission. The controller determines its omission rate from the available forward loss and does not require additional probe passes or prior rate calibration. The controls help explain why the omitted gradient and the resulting parameter update must nevertheless be considered separately.

Moment continuation exceeded freezing by +0.577 percentage points in the six-seed CNN study. Replay was also competitive, with mean accuracy 0.178 points higher than LGPB-MC; the reported LGPB-MC-minus-replay contrast was −0.178 points. With an explicit zero gradient, Adam's uncorrected moment ratio decays by $\beta_1 / \sqrt{\beta_2} \approx 0.90045$ per omitted step, while bias correction, learning-rate scheduling, $\varepsilon$, and decoupled weight decay also influence parameter displacement. Both continuation and replay therefore maintain movement that freezing removes. However, changing prefix updates also changes subsequent losses and future gate decisions. The comparison supports continued prefix motion within the tested procedures, without isolating its effect under an identical sequence of omissions.

The scheduling controls showed that a current loss signal was not necessary to obtain comparable observed CNN savings and accuracy when an epoch-level omission profile was supplied. Random and periodic schedules used that archived profile offline, so the comparison assessed selection at a matched omission budget without including the cost of obtaining the budget for a new workload. The 300-epoch ViT study showed a larger scheduling difference: at nearly identical omission rates and time savings of approximately 8.67%, periodic selection incurred a 1.227-point accuracy deficit and LGPB-MC a 14.705-point deficit.

One possible explanation is that stochastic input and label mixing weaken the relationship between a single mini-batch loss and underlying optimization progress. This could make a loss threshold select particular perturbation conditions [17]. Architecture, augmentation, including MixUp and label smoothing, and optimization changed together between the CNN and ViT experiments, so the present comparison cannot identify the cause. Direct comparisons with and without MixUp and label smoothing would test this explanation. The supported observation is that periodic selection retained the time saving while avoiding the large loss-gated accuracy deficit in this ViT configuration.

## 6.2. Prefix updating during adaptation

The adaptation experiments tested whether selective updating still helped after improving full-gradient execution. With the established timm attention implementation used throughout, BF16 with automatic SDPA reduced complete ViT adaptation time by 43.25% and 42.78% relative to FP32/math attention. Both sources remained within the prespecified 0.30-point accuracy margin. This optimized reference provided the basis for measuring the additional contribution of prefix omission.

Periodic refreshing retained approximately 20% savings beyond that reference and recovered some of the accuracy lost by freezing. Across the two sources, freezing saved 26.27% and 26.95%, with common-FP32 accuracy deficits of 0.72 and 0.76 points. Periodic refreshing saved 20.84% and 19.69%, with deficits of 0.16 and 0.44 points, improving accuracy relative to freezing by 0.56 and 0.32 points. The measured choices therefore offered different tradeoffs: freezing saved the most time, periodic refreshing recovered part of the accuracy, and full updating produced the highest final accuracy. These are three observed configurations, not a continuous tradeoff curve. Periodic refreshing met the 0.30-point screen for source1501 but not source1502; its approximately 20% marginal saving must be considered together with the 0.16–0.44-point accuracy deficit.

The Pet evaluation produced a different result. Freezing the stem and first two residual stages met the declared accuracy margin while saving approximately 35% of complete adaptation time. Periodic refreshing saved approximately 26% but failed the accuracy criterion. Thus, the accuracy recovery associated with periodic updating in trained-ViT adaptation did not extend uniformly to this pretrained CNN setting. The earlier $96 \times 96$ pretrained-ResNet experiment also found accuracy recovery from periodic updating, but its dataset, training procedure, input resolution, partition constraints, and baseline differed from the $224 \times 224$ Pet evaluation (Appendix A.3). These comparisons support testing full, frozen, and periodic prefixes directly; they do not attribute the differing outcomes to architecture alone.

Two possible explanations warrant further study. Adapting early and midlevel features learned from a much larger dataset could distort representations useful for the 2,944-image, 37-class Pet training split [8]. Alternatively, periodic-r4 updating pauses prefix AdamW moments and optimizer age while the global cosine learning-rate schedule continues. The prefix received 173 active updates and the suffix 690, with the classifier's initial learning rate tenfold higher (Section 4.4). This combination could temporarily misalign prefix and suffix adaptation. Representation drift and its contribution to test error were not measured, so neither explanation is established. The present comparisons also do not identify an optimal refresh rate beyond the tested conditions.

### 6.3. Execution costs and alternative approaches

The supporting experiments showed why reductions in arithmetic or memory cannot by themselves establish faster training (Table A.1). Sampled weight gradients reduced incremental memory allocation by approximately 15% and ran faster than a custom all-token implementation, but remained 4.97–13.82% slower than native backpropagation because of custom execution overhead. In the attention-layout study, an explicit forward compatibility copy accounted for approximately 0.5% of linked profiled GPU duration. Layout changes also interacted with dropout trajectories and with how autograd activity was attributed to worker threads. These observations make the measured native reference and the timing definition consequential parts of an efficiency comparison.

Including required auxiliary work also changed the interpretation of the alternatives. Charging auxiliary-head calibration changed a small raw training reduction for detached local objectives into a 5.69–8.28% net time increase, alongside accuracy deficits of 8.26–12.18 points. Mid-training width growth and similarity token recovery reduced marginal run time by approximately 21.5–23.5%. However, width growth delayed sustained target crossings, and including historical source-training time reduced the token-recovery saving to approximately 1.1%. The relevant saving therefore depends on whether the question concerns an additional adaptation run or the cost of obtaining and adapting the source model.

Numerical similarity and task accuracy also answered different questions. In the BF16 experiments, fresh AdamW amplified small coordinate sign differences enough to exceed early three-update parameter-distance criteria. Key-bias swaps showed that a parameter's contribution to a norm did not map directly to its effect on outputs under BF16 and FP32 evaluation (Appendix A.4). A separately specified five-epoch study with explicit FP32 loss established task-level accuracy for that adaptation procedure. It did not change the outcome of the earlier numerical checks or establish FP32 loss as the cause of improved agreement.

Omitting backward computation through a contiguous prefix required no custom kernels and preserved forward activations. Differentiation could stop at the module boundary, and measured savings persisted in FP32 CNN training, BF16/SDPA ViT adaptation, and BF16 Pet adaptation. This provides a practical basis for selective updating, provided that the accompanying accuracy difference and the complete cost of the chosen procedure are measured.

### 6.4. Scope, limitations, and future directions

The studies support different levels of inference. The nine-seed CNN confirmation evaluated prespecified comparisons across independent training runs; the six-seed follow-ups provided exploratory estimates. The ViT adaptation experiments repeated two source-specific learning trajectories across six timing sessions. Those repetitions measured execution variability and did not add independent accuracy observations. The Pet study added 24 fresh adaptation seeds, $224 \times 224$ inputs, and an official test set held unopened through development and final training. Its inference remains conditional on one public ImageNet-pretrained backbone and the shared test sample. Semantic or source-image overlap with pretraining has not been audited. All timings were obtained in the RTX 5080 environment, and the Pet seeds shared one timing session.

Initialization, architecture, pretraining, dataset, resolution, budget, and optimizer semantics were not independently crossed. The differences among study settings therefore motivate hypotheses rather than establish causal boundaries. Further studies should examine representation drift and update schedules using additional pretrained sources, larger models, other accelerators, and distributed execution. New controllers should be compared with both freezing and inexpensive periodic schedules under the same optimized reference. The failed primary Pet comparison and successful secondary freezing comparison remain distinct findings: useful savings were obtained with a simple control. Future policy development will require separate development and evaluation data, without tuning on the now-opened Pet test set.

## 7. Reproducibility and availability

Versioned records distinguish protocols fixed before evaluation, development decisions, raw results, and subsequent checks. Reanalysis of the original nine-seed confirmation reproduced the paired accuracy intervals and geometric time ratios. Follow-up checks covered configurations, source hashes, update decisions, counts, and timing calculations. In each of the full BF16 and selective adaptation studies, all 72 final scoring-policy rescores reproduced exactly, and independent analysis reconstructed metrics and paired decisions from saved logits. Pet training-state checks covered all 72 trajectories. Its 144 repeated internal-validation scoring checks and 144 official-test checkpoint rescores reproduced saved logits exactly. We also verified source, runtime, and input hashes; disjoint training and test identifiers; and optimizer and data-stream records. No training was rerun during the final review.

The reproducibility collection contains selected study source packages, analysis scripts, protocols, source provenance, reviewed results, and an index linking manuscript claims to the original records. The Pet package includes the fixed source and analysis rules, paired logits and timing evidence, and a NumPy/SciPy reconstruction of the intervals and decisions. The collection documents software and hardware environments and seed-level outputs. The code and processed evidence are publicly available at https://github.com/osmar235/Partial-backpropagation-for-efficient-neural-network-training-and-adaptation and archived in Zenodo (version 1.0.1; DOI: 10.5281/zenodo.24268905). Appendix B identifies the supporting study records.

## 8. Conclusion

Partial backpropagation reduced training and adaptation time under specific tested conditions, with its practical value determined by update scheduling, optimizer-state treatment, and the execution reference. LGPB-MC met the prespecified CNN criterion, whereas periodic selection better preserved accuracy in the from-scratch ViT comparison. Periodic adaptation retained additional savings beyond optimized full ViT execution but met the accuracy screen for only one of the two sources.

In the independent Pet evaluation, freezing met the prespecified joint accuracy/time criterion and periodic refreshing did not. Together, these findings support comparing full, frozen, and periodic prefix updates under the same optimized execution conditions and reporting the accuracy cost alongside the time saving. They identify useful procedures within the studied settings while leaving the causes of their differing performance open to further investigation.

## Declarations

**CRediT authorship contribution statement.** Osmar Pinto Neto: Conceptualization, Methodology, Software, Validation, Formal analysis, Investigation, Data curation, Visualization, Project administration, Writing – original draft, Writing – review and editing.

**Generative AI and AI-assisted technologies.** ChatGPT (OpenAI) and Gemini (Google) were used to assist with code development, experiment orchestration, literature organization, figure preparation, and manuscript drafting and revision. The author reviewed and verified all analyses, references, and final manuscript content and takes full responsibility for the submitted work.

**Competing interests.** The author declares no competing interests.

**Funding.** This research received no external funding.

# Appendix A. Additional comparisons and methodological details

## A.1. Original confirmation and short-duration pilot studies

The nine-seed CNN confirmation (seeds 41–49) used paired t intervals with eight degrees of freedom for accuracy and for log training-time ratios. Time-ratio intervals were exponentiated for reporting. The −1.0-point noninferiority margin applied to the declared Adam comparison. Adan had paired effect intervals but no separate noninferiority margin, and its learning rate was selected during earlier development. Seeds 41–49 were reserved until the controller, learning rates, timing procedure, and analysis were fixed. However, CIFAR-10 evaluation images had already informed development, including Adan learning-rate selection. The reserved seeds therefore provided independent training trajectories on an evaluation dataset that had previously been used in development.

Before the 30-epoch (5,880-update) confirmation, a pilot with a fixed protocol evaluated the controller at 500 updates. It saved 12.46% of median training time with a median accuracy deficit of 1.47 points. Extending the budget to 540 updates saved 5.59%, with a deficit of 0.21 point, and did not meet the requirement for a nonnegative median accuracy difference. The same controller subsequently met the nine-seed criteria in the longer, augmented 30-epoch experiment with cosine learning-rate decay (Section 5.1). These results show that the utility of prefix omission depends on the training duration and schedule.

## A.2. Sensitivity and intermediate target outcomes

The six CNN sensitivity variants used seeds 57–62 and compared each variant directly with the fixed LGPB-MC reference rather than full Adam. Setting the loss exponential-moving-average decay to $\rho = 0.90$ changed accuracy by −0.268 point [−0.505, −0.032] with geometric wall ratio 0.9748 [0.9196, 1.0333]. Setting $\rho = 0.99$ gave −0.095 point [−0.385, +0.195] and wall ratio 0.9840 [0.9587, 1.0100]. Removing the forced-full refresh cap gave −0.517 point [−0.768, −0.266] and wall ratio 0.9438 [0.9293, 0.9585]. Using a stem-only prefix gave +0.105 point [−0.00031, +0.21031] and wall ratio 1.0962 [1.0643, 1.1290]. Enlarging the prefix gave −0.823 point [−1.135, −0.512] and wall ratio 0.9502 [0.9294, 0.9714]. All intervals are exploratory and unadjusted.

In the sensitivity study, the fixed reference took 216.70 seconds for seed 57 and 354.47–375.17 seconds for the other five seeds. Independent hardware telemetry was unavailable to establish the cause. All seeds were retained, and this timing variation limits interpretation of small differences. In the CIFAR-100 extension, both LGPB-MC and full Adam reached the 40% and 50% accuracy targets. The corresponding LGPB-MC/full time ratios were 0.8950 and 0.9420; neither method reached 60%. With AdamW on CIFAR-10, the time-to-80% ratio was 0.9705 [0.9001, 1.0464]. A saving over the complete training budget therefore did not imply faster attainment of every intermediate accuracy target.

## A.3. Adaptive controller follow-up and alternative efficiency routes

A subsequent from-scratch ViT pilot compared gates informed by boundary and mixing information with schedules that did not use the current loss. The tested adaptive procedures did not improve the joint accuracy/time outcome. Matching the omission budget forced a substantial proportion of omissions and constrained the controller's choices. Small numerical differences also developed during nominally full warm-up, preventing attribution of the outcomes to a single isolated mechanism.

The alternative-method experiments in Table A.1 used distinct procedures. Increasing network width during training preserved model function at the expansion check, but accuracy deteriorated after the following epoch. Pretrained ResNet adaptation used resized $96 \times 96$ inputs under the pretrained-backbone setup used in that experiment. The detached local-objective experiment followed repair and qualification of the full-gradient reference, which reproduced its recorded losses exactly. Its measured cost included 128 calibration updates per auxiliary head. For similarity token recovery, a follow-up optimizer reset improved accuracy by 0.06 and 0.12 point, leaving deficits of 0.74 and 0.14 point. This did not change the conclusion from the two-source screen.

### A.3.1. Supporting diagnostic comparisons

Supporting experiments compared progressive width growth, pretrained ResNet prefix schedules, detached local objectives, similarity token recovery, side adaptation, and sampled weight gradients with their respective controls. Table A.1 summarizes the accuracy and cost results under each experiment's protocol.

Table A.1. Accuracy and time tradeoffs in supporting experiments. Values separated by a slash refer to two development seeds or sources. Accuracy deficits are in percentage points. Each row compares a candidate against controls within its own timing scope and budget.

| Route | Measured cost result | Quality or implementation finding |
| --- | --- | --- |
| Mid-training width growth | 23.54% / 21.99% complete fixed-run saving | Deficits 1.40 / 0.12; sustained 80% reached later than full |
| Pretrained ResNet periodic prefix | 39.91% / 38.81% complete adaptation saving | Deficits 1.52 / 0.96; head-then-full control saves 11.66% / 11.38% with deficits 0.26 / 0.20 |
| Detached local objectives | 8.28% / 5.69% slower with calibration included | Deficits 8.26 / 12.18 against a repaired, qualified full reference |
| Similarity token recovery | 22.55% / 21.51% charged recovery saving | Deficits 0.80 / 0.26; source-inclusive accounting saving about 1.10% / 1.07% |
| Side adaptation | 20.71–26.19% savings | Deficits 1.20 / 2.12 against strongest controls |
| Sampled weight gradients | 4.97–13.82% slower than native in four conditions | Incremental allocation approximately 15% lower; custom execution overhead remains material |

Periodic prefix updates in pretrained ResNet adaptation improved accuracy over a permanently frozen backbone by 1.70 and 2.20 points. They reached the secondary 92% target 30.14% and 29.05% sooner than head-then-full fine-tuning, but had larger final accuracy deficits: 1.52 / 0.96 points, compared with 0.26 / 0.20 points. For similarity token recovery, including historical source-checkpoint training time reduced an approximately 22% marginal saving to approximately 1.1% of total accounted time. Sampled weight gradients reduced incremental memory allocation by approximately 15% and ran faster than a custom all-token implementation, but were 4.97–13.82% slower than native PyTorch backpropagation. These comparisons show how the reference implementation and the operations included in timing affect the reported saving.

## A.4. Attention implementation screens, numerical diagnostics, and source-cost accounting

Before the main BF16 adaptation study, modifying the packed-QKV layout in our native attention implementation saved 6.34% and 6.40% of median complete adaptation time across the two source checkpoints. It was faster in all 16 paired comparisons and reproduced learning exactly, although it did not reach the initial 10% discovery target. We then compared this modification with the established timm implementation, which separates packed QKV using unbind. Timm reduced native FP32 execution time by 6.07–9.68% across four source/shape conditions, and our adapter provided no consistent additional benefit. All subsequent FP32/BF16 and selective adaptation comparisons in Sections 5.4 and 5.5 therefore used the timm reference. The local implementation result remains separate from the main execution and selective-update results.

All BF16 methods exceeded an early prespecified maximum parameter-distance limit relative to FP32 after three updates, even though aggregate gradient cosine similarity remained high. Analysis of saved tensors showed that fresh AdamW states could amplify small coordinate sign differences near zero into larger parameter steps. Retaining recent moment history reduced relative disagreement, whereas archived history behaved differently depending on the metric and input. Key-bias interventions further showed that contributions to parameter-space norms did not translate directly into output changes. Key-only swaps had near-zero effects under FP32 evaluation but measurable effects under BF16, and restoring key bias alone did not remove the full BF16 output discrepancies. These observations motivated task-level validation of the main five-epoch adaptation procedure with explicitly computed FP32 cross-entropy loss.

Including historical source-checkpoint pretraining time changed the scope of the adaptation savings. BF16/automatic SDPA saved 2.26% and 2.33% of combined source-plus-adaptation time. Periodic prefix adaptation saved 0.65% and 0.62% relative to optimized full adaptation under that accounting. In the attention-copy profiling experiment, which used 64 ordinary blocks, 4,096 measured full updates, and 16 traces, explicit forward compatibility copies accounted for approximately 0.5% of linked GPU activity. Ordinary cross-layout timing ranged from −45.97% to +29.63%, with positive values in 24/32 pairs, and interacted with normal dropout trajectories. Reconstructing raw GPU events against CPU phase intervals placed 61.81–68.73% of linked GPU activity duration within the backward phase. This distinction between event attribution and elapsed time is necessary when interpreting worker-thread autograd profiles.

### A.5. Pet baseline qualification and precision planning

Pet baseline qualification used seeds 2601–2603, the same internal split, and the 15-epoch training procedure. Mean validation accuracy was 92.3913% for FP32/TF32 and 92.7536% for BF16. BF16 saved 34.67–35.97% of complete time across paired development runs. The FP32 baseline exceeded the prespecified accuracy floors of 85% for the mean and 82% for each seed. The largest BF16 deficit under own-precision scoring was 0.272 point, within the 0.30-point screen, and every BF16 pair was faster. These comparisons established development readiness and did not use the final test outcomes.

The separate selective-update development comparison used seeds 2701–2706. Relative to full BF16 adaptation, freezing produced a mean validation difference of +0.181 point and mean paired complete-time saving of 35.77%. Periodic-r4 produced −0.340 point and 26.92% saving. These results were retained, and periodic updating was designated primary and freezing secondary before final evaluation. Neither update cadence nor prefix boundary was selected through a parameter sweep. All final evaluation seeds differed from both earlier seed groups.

The development SD of periodic-minus-full accuracy differences was 0.641615 point across six pairs. Its one-sided 95% chi-square upper SD bound was 1.340499 points, using five degrees of freedom. Achieving a paired-t interval half-width of 0.20 point required 42 or 175 pairs under these respective planning SDs. With the practical cap of 24 pairs, projected half-widths were 0.270930 and 0.566043 point. The projected failure to meet the precision target was disclosed before evaluation. In the final test analysis, the paired SD was 0.387870 point and the attained half-width was 0.163783. Neither the margin nor the seed cap changed after test access.

Official-test cache preparation took 11.231 s. Separately measured test assessment included cache, model, and checkpoint loading; scoring in both modes; and writing logits. Mean times were 1.884 s for full adaptation, 1.901 s for periodic updating, and 1.882 s for freezing. The Pet evidence package contains the training and test-access controls, exact source hashes, individual seed results, and the fixed analysis. Restart behavior for completed runs was checked on artificial data before evaluation. The experiment completed in one uninterrupted launch, and every original result file remained unchanged during review.

## Appendix B. Supporting study records

The local evidence collection links each manuscript result to its original reviewed study record. Table B.1 lists stable project identifiers connecting the versioned manuscript, source hashes, and machine-readable result index with the underlying data and verification records.

**Table B.**1. Mapping between manuscript sections and archived project study records.

| Manuscript evidence | Original study identifiers | Source and results collection |
| --- | --- | --- |
| CNN confirmation and controls | Stage6B; Stage7B/C/D/E | Legacy Stage6B release and public_candidate_v1 archived study sources/reviews |
| ViT transfer and controller follow-up | Stage8B v2; Stage9E | Frozen stage8/stage9 scripts, protocols and reviewed result directories |
| Growth and alternative routes | Stage11B; Stage12A; Stage13C; Stage14B/C; Stage15A | Archived study sources and per-study review records |
| QKV and competitive reference | qkv_training; attention_reference | QKV source/evidence and attention_reference addenda |
| Precision and functional diagnostics | optimized_execution; optimizer_sensitivity; key_bias_function | Corresponding frozen source and results addenda |
| Optimized full and selective adaptation | bf16_continuation; optimized_prefix_cost; prefix_adaptation | Paired source/results addenda with checkpoints, logits and portable summaries |
| Remaining copy and sampled gradients | attention_copy_profile; sampled_weight_cost | Frozen diagnostic sources and reviewed saved results |
| Independent Pet evaluation | Pet qualification, development and final evaluation | Frozen source, 24-seed final logits/times, complete audits and portable paired analysis |